\documentclass[10pt]{article}

\usepackage[preprint]{tmlr}
\usepackage{amsmath,amssymb,amsthm,mathtools}
\usepackage{bm}
\usepackage{booktabs}
\usepackage{enumitem}
\usepackage{microtype}
\usepackage[colorlinks=true,allcolors=blue]{hyperref}
\usepackage[nameinlink,capitalise,noabbrev]{cleveref}
\crefname{assumption}{assumption}{assumptions}
\Crefname{assumption}{Assumption}{Assumptions}
\crefname{lemma}{lemma}{lemmas}
\Crefname{lemma}{Lemma}{Lemmas}
\crefname{proposition}{proposition}{propositions}
\Crefname{proposition}{Proposition}{Propositions}
\crefname{remark}{remark}{remarks}
\Crefname{remark}{Remark}{Remarks}
\crefname{definition}{definition}{definitions}
\Crefname{definition}{Definition}{Definitions}
\crefname{theorem}{theorem}{theorems}
\Crefname{theorem}{Theorem}{Theorems}
\crefname{corollary}{corollary}{corollaries}
\Crefname{corollary}{Corollary}{Corollaries}
\crefname{section}{section}{sections}
\Crefname{section}{Section}{Sections}
\crefformat{section}{#2Section~#1#3}
\Crefformat{section}{#2Section~#1#3}
\crefname{subsection}{section}{sections}
\Crefname{subsection}{Section}{Sections}
\crefformat{subsection}{#2Section~#1#3}
\Crefformat{subsection}{#2Section~#1#3}
\crefname{appendix}{appendix}{appendices}
\Crefname{appendix}{Appendix}{Appendices}

\newtheorem{theorem}{Theorem}[section]
\newtheorem{proposition}[theorem]{Proposition}
\newtheorem{lemma}[theorem]{Lemma}
\newtheorem{corollary}[theorem]{Corollary}
\theoremstyle{definition}
\newtheorem{assumption}[theorem]{Assumption}
\newtheorem{remark}[theorem]{Remark}
\newtheorem{definition}[theorem]{Definition}

\newcommand{\R}{\mathbb{R}}
\newcommand{\E}{\mathbb{E}}
\newcommand{\Pp}{\mathbb{P}}
\newcommand{\Law}{\mathcal{L}}
\newcommand{\N}{\mathcal{N}}
\newcommand{\Id}{I_d}
\newcommand{\pdata}{p_{\mathrm{data}}}
\newcommand{\Wtwo}{W_2}
\newcommand{\norm}[1]{\left\lVert #1\right\rVert_2}
\newcommand{\ip}[2]{\left\langle #1,#2\right\rangle}
\newcommand{\Tr}{\operatorname{Tr}}
\newcommand{\Cov}{\operatorname{Cov}}
\newcommand{\supp}{\operatorname{supp}}

\newcommand{\scoreerr}{\varepsilon_{\mathrm{score}}}
\newcommand{\dd}{\,\mathrm{d}}

\title{Intrinsic-Dimension-Dependent Wasserstein Bounds\\
for Denoising Diffusion Probabilistic Models}
\author{\name Kazuma Hiro\\
\addr The University of Osaka}
\date{July 2026}

\begin{document}
\maketitle

\begin{abstract}
Many convergence bounds for denoising diffusion probabilistic models (DDPMs) depend on the ambient dimension. This dependence can make the bounds pessimistic for data with low intrinsic dimension, such as the image datasets studied by \citet{pope2021intrinsic}. \citet{huang2026optimal} obtained Kullback--Leibler bounds for DDPMs with optimal dependence on the intrinsic dimension up to logarithmic factors. We prove a nonasymptotic bound on the 2-Wasserstein distance between the output of the original DDPM sampler and the forward marginal at an early stopping time $\delta$. We impose a covering-number condition with intrinsic dimension $k$ on the bounded data support and a Lipschitz condition on the learned posterior mean. For suitable time grids and stopping times, the time-discretization term is at most $Ce^{R^2/(e^{2\delta}-1)}\kappa\sqrt{k\log k}$ for a constant $C$, where $R$ is the support radius and $\kappa$ controls the step sizes. The bound also accounts for Gaussian initialization and for score estimation error measured in $L^2$ under the forward marginals. The proof combines synchronous coupling with the martingale property of the posterior mean and uses the I--MMSE identity, which relates mutual information and minimum mean-square error, to control the accumulated discretization error through the metric entropy of the data support.
\end{abstract}


\section{Introduction}

Diffusion models have become a leading approach to high-dimensional generative modeling \citep{ho2020ddpm,song2021score}.
Given independent samples from an unknown distribution $\pdata$ on $\R^d$, diffusion models gradually add Gaussian noise to the data and learn to reverse this process.
Let $\hat p$ denote the distribution generated by the resulting sampler.
A central theoretical question is how close $\hat p$ is to $\pdata$ in a given probability metric or divergence.

\paragraph{Convergence analysis in KL divergence and total variation distance}
Most existing theory measures the sampling error in the Kullback--Leibler (KL) divergence or the total variation (TV) distance.
This choice is analytically convenient.
Girsanov's theorem \citep[Theorem~5.22]{legall2016brownian} bounds the relative entropy between the laws of the reverse-time processes in terms of their drift discrepancy.
Pinsker's inequality then gives a bound in TV distance.
Convergence bounds that quantify the dependence on the ambient dimension are available under weak assumptions on the data distribution \citep{chen2023sampling,chen2023improved,benton2024nearly,li2025od}.
In the sharpest general bounds, the dimension enters at order $d$ once the factors involving accuracy, score estimation, and time discretization are separated.
This linear dependence is essentially unavoidable without further structure \citep{benton2024nearly}.
Thus, for these discrepancy measures, the convergence theory of diffusion models in terms of the ambient dimension is now relatively well developed.

\paragraph{Convergence analysis in the 2-Wasserstein distance}
Convergence in the 2-Wasserstein distance $W_2$ has also attracted increasing attention in recent years \citep{gao2025wasserstein,bruno2025wasserstein,arsenyan2025assessing,gentiloni2025beyond,beyler2025convergence,yu2025advancing}.
In several settings, existing bounds on $\Wtwo(\pdata,\hat p)$ scale as $\sqrt d$.
These Wasserstein analyses generally rely on assumptions such as log-concavity or semiconvexity of the target distribution, or regularity of the learned score.
A direct coupling analysis must control how errors propagate between the exact and approximate sampling trajectories.

The $W_2$ distance is well defined for distributions with finite second moments, including singular distributions.
Its transport cost captures the geometry of the sample space.
For example, the Fr\'echet Inception Distance used to evaluate image generation equals the squared $W_2$ distance between Gaussian approximations of the Inception feature distributions \citep{heusel2017gans}.
Quantitative control of moments or Euclidean transport costs from KL divergence generally requires additional integrability assumptions \citep{beyler2025convergence}.
These considerations motivate a direct analysis in $W_2$.

\paragraph{Low-dimensional structure of data}
Worst-case bounds in the ambient dimension can be pessimistic for high-dimensional data.
Under the manifold hypothesis, such data concentrate on or near a set described by relatively few effective variables, whose number is referred to as the intrinsic dimension.
For example, an ImageNet image with $224\times224$ RGB pixels has ambient dimension $150{,}528$, and \citet{pope2021intrinsic} estimated intrinsic dimensions ranging from $26$ to $43$.
Similar behavior has been observed for MNIST and CIFAR-10.
This gap motivates the study of diffusion samplers whose iteration complexity reflects the intrinsic dimension of the data.

Recent studies have established such adaptivity in KL divergence and TV distance.
In TV distance, \citet{li2024adapting} showed that DDPMs can adapt to unknown low-dimensional structure when their coefficients are chosen appropriately, and their bounds were improved by \citet{li2025od} and \citet{liang2025lowdimtv}.
In KL divergence, \citet{azangulov2024manifold} analyzed diffusion models under the manifold hypothesis, and \citet{potaptchik2024linear} showed that the required number of iterations is linear in the intrinsic dimension up to logarithmic factors.
Furthermore, \citet{huang2026optimal} established sharp intrinsic-dimension dependence for the original DDPM sampler under a metric-entropy assumption on the support of the data.
Here we ask whether the time-discretization error of the original DDPM sampler in $W_2$ can be controlled by the intrinsic dimension.

\paragraph{Contributions of this work}
For the original DDPM sampler, we establish a $W_2$ bound in which the time-discretization term depends on the intrinsic dimension of the data.
Following work in KL divergence \citep{huang2026optimal} and TV distance \citep{li2024adapting,liang2025lowdimtv}, we describe intrinsic dimension in terms of the metric entropy of the data support.
This formulation accommodates singular distributions and general compact supports satisfying the covering condition.

\Cref{thm:main} bounds the distance between the sampler output and the forward marginal at the early stopping time.
The bound accounts for Gaussian initialization, score estimation, and time discretization.
Apart from a stability factor common to all three terms, the time-discretization term is controlled by the intrinsic dimension, with no explicit dependence on the ambient dimension.

Our analysis uses the I--MMSE identity \citep{guo2005mutual}, which relates the derivative of mutual information with respect to the signal-to-noise ratio to the minimum mean-square error (MMSE) in a Gaussian channel.
Information-theoretic tools have previously been used to analyze diffusion models \citep{kong2023information,reeves2025information}.
\citet{reeves2025information}, in particular, bound sampling error in terms of mutual information.
The concurrent work of \citet{wainwright2026denoising} combines I--MMSE and metric entropy to study discretization error in KL divergence and bounds a weighted integral of the change in MMSE by mutual information, as in \Cref{lem:information-budget}.
We combine these information-theoretic estimates with synchronous coupling to control the time-discretization error in $W_2$.

\section{Preliminaries}
\label{sec:setup}

\subsection{Forward Ornstein--Uhlenbeck process}

Let $X_0\sim\pdata$ be an $\R^d$-valued random vector satisfying $\E\left[\norm{X_0}^2\right]<\infty$.
Consider the Ornstein--Uhlenbeck process
\begin{equation}
    \dd X_t=-X_t\dd t+\sqrt{2}\,\dd W_t,
    \qquad t\in[0,T]
    \label{eq:forward-sde}
\end{equation}
where $W$ is a standard $d$-dimensional Brownian motion independent of $X_0$.
For each $t\in[0,T]$, the following identity in distribution holds jointly with $X_0$:
\begin{equation}
    X_t\overset{\mathrm d}=e^{-t}X_0+\sigma_t Z,
    \qquad
    \sigma_t:=\sqrt{1-e^{-2t}},
    \qquad Z\sim\N(0,\Id)
    \label{eq:forward-marginal}
\end{equation}
Here $Z$ is independent of $X_0$. For $t>0$, let $q_t$ denote the density of $X_t$ and let $s_t(x):=\nabla\log q_t(x)$ be its score.

\subsection{Reverse-time diffusion process}

The reverse-time SDE corresponding to \eqref{eq:forward-sde} is
\begin{equation}
    \dd Y_t=\bigl\{Y_t+2s_{T-t}(Y_t)\bigr\}\dd t+\sqrt{2}\,\dd B_t,
    \qquad t\in[0,T)
    \label{eq:reverse-sde}
\end{equation}
Here $B$ is a standard $d$-dimensional Brownian motion.
By \citet[Theorem~2.1]{haussmann1986time}, the time-reversed process $Y_t:=X_{T-t}$ satisfies \eqref{eq:reverse-sde} for $0\le t<T$.
Pathwise uniqueness on this interval follows from \citet[Theorem~5.2.5]{karatzas1998brownian}.

For later use, define the posterior mean by $\mu_t(x):=\E\left[X_0\mid X_t=x\right]$ and the posterior covariance by $\Sigma_t(x):=\Cov(X_0\mid X_t=x)$.
Tweedie's formula \citep{efron2011tweedie} gives
\begin{equation}
    \mu_t(x)=\frac{x+\sigma_t^2s_t(x)}{e^{-t}},
    \qquad
    s_t(x)=\frac{e^{-t}}{\sigma_t^2}\mu_t(x)-\frac{x}{\sigma_t^2}
    \label{eq:tweedie}
\end{equation}
Substituting \eqref{eq:tweedie} into \eqref{eq:reverse-sde} gives
\begin{equation}
    \dd Y_t=
    \left\{
       \left(1-\frac{2}{\sigma_{T-t}^2}\right)Y_t
       +\frac{2e^{-(T-t)}}{\sigma_{T-t}^2}\mu_{T-t}(Y_t)
    \right\}\dd t+\sqrt{2}\,\dd B_t
    \label{eq:reverse-posterior}
\end{equation}

\subsection{DDPM and its semilinear interpolation}

We fix the reverse-time grid
\begin{equation}
    0=t_0<t_1<\cdots<t_N<t_{N+1}=T
    \label{eq:grid}
\end{equation}
For $n=0,\ldots,N$, define
\begin{equation}
    \alpha_n:=e^{-2(t_{n+1}-t_n)},
    \qquad
    \bar\alpha_n:=\prod_{i=n}^{N}\alpha_i=e^{-2(T-t_n)}
    \label{eq:alpha}
\end{equation}
We first define the discrete DDPM sampler.
Given a score estimator $\hat s_t$, let $(\widetilde Y_n)_{n=0}^N$ be the discrete-time sequence generated by
\begin{align}
    \widetilde Y_0&\sim\N(0,\Id),\notag\\
    \widetilde Y_{n+1}
    &=\frac{1}{\sqrt{\alpha_n}}
       \left\{\widetilde Y_n+(1-\alpha_n)
       \hat s_{T-t_n}(\widetilde Y_n)\right\}
       +\sqrt{\frac{(1-\alpha_n)(1-\bar\alpha_{n+1})}
       {1-\bar\alpha_n}}\,Z_n
\label{eq:ddpm-update}
\end{align}
where $n=0,\ldots,N-1$, and $Z_0,\dots,Z_{N-1}$ are mutually independent standard Gaussian vectors, also independent of $\widetilde Y_0$.
Equation \eqref{eq:ddpm-update} is the original DDPM update of \citet{ho2020ddpm}, written in the Ornstein--Uhlenbeck time parametrization \eqref{eq:alpha} with the learned score $\hat s_{T-t_n}$.
Here $n$ indexes the discrete reverse-time steps.

Define the posterior mean estimator induced by $\hat s_t$ as
\begin{equation}
    \hat\mu_t(x):=\frac{x+\sigma_t^2\hat s_t(x)}{e^{-t}}
    \label{eq:muhat}
\end{equation}
We now construct a continuous-time process $\hat Y$ whose grid-point values have the same joint law as the sequence generated by \eqref{eq:ddpm-update}.
We take $\hat Y_{t_0}\sim\N(0,\Id)$ independent of the Brownian motion $B$.
On each grid interval, we retain the time-dependent linear and diffusion coefficients in \eqref{eq:reverse-posterior}, evaluate the linear drift at $\hat Y_t$, and replace the posterior mean by its learned estimate at the left endpoint:
\[
    \mu_{T-t}(Y_t)
    \quad\longrightarrow\quad
    \hat\mu_{T-t_n}(\hat Y_{t_n}),
    \qquad t\in[t_n,t_{n+1}]
\]
This gives the following semilinear SDE on $[t_n,t_{n+1}]$:
\begin{equation}
    \dd\hat Y_t=
    \left\{
       \left(1-\frac{2}{\sigma_{T-t}^2}\right)\hat Y_t
       +\frac{2e^{-(T-t)}}{\sigma_{T-t}^2}
         \hat\mu_{T-t_n}(\hat Y_{t_n})
    \right\}\dd t+\sqrt{2}\,\dd B_t
    \label{eq:interpolation}
\end{equation}
The following proposition relates the grid-point values of the interpolation \eqref{eq:interpolation} to the discrete sampler \eqref{eq:ddpm-update}. The result follows from \citet[Theorem~1]{huang2026optimal}.

\begin{proposition}[Exact realization of the DDPM recursion at the grid points]
\label{prop:interpolation}
We construct $\hat Y$ recursively from \eqref{eq:interpolation}.
Solving \eqref{eq:interpolation} over successive grid intervals yields Gaussian innovations $Z_0,\ldots,Z_{N-1}$ with law $\N(0,\Id)$, mutually independent and independent of $\hat Y_{t_0}$.
For each $n=0,\ldots,N-1$, the grid-point values satisfy
\begin{align*}
    \hat Y_{t_{n+1}}
    ={}&\frac{1}{\sqrt{\alpha_n}}
       \left\{\hat Y_{t_n}+(1-\alpha_n)
       \hat s_{T-t_n}(\hat Y_{t_n})\right\}+\sqrt{\frac{(1-\alpha_n)(1-\bar\alpha_{n+1})}
       {1-\bar\alpha_n}}\,Z_n\notag
\end{align*}
Since the initial conditions and Gaussian innovations in the two recursions have the same joint distribution, it follows that
\begin{align*}
    (\widetilde Y_0,\ldots,\widetilde Y_N)
    \overset{\mathrm d}{=}
    (\hat Y_{t_0},\ldots,\hat Y_{t_N})
    \notag
\end{align*}
Thus the grid-point values of the interpolation \eqref{eq:interpolation} reproduce the original DDPM recursion in law.
\end{proposition}

\section{Intrinsic dimension and analytical assumptions}
\label{sec:assumptions}

\subsection{Metric-entropy structure}

Following \citet[Chapter~5]{wainwright2019high} and \citet[Section~4.1.1]{huang2026optimal}, we describe the low-dimensional structure of the data support through its Euclidean metric entropy.

\begin{definition}[Covering numbers and metric entropy]
For $x\in\R^d$ and $\varepsilon>0$, let $B(x,\varepsilon):=\{y\in\R^d:\norm{y-x}\le\varepsilon\}$.
For a set $A\subset\R^d$, define $N_{\mathrm{cov}}(A,\norm{\cdot},\varepsilon)$ as the minimum number of balls of radius $\varepsilon$, with centers in $\R^d$, needed to cover $A$.
Its logarithm $\log N_{\mathrm{cov}}(A,\norm{\cdot},\varepsilon)$ is called the Euclidean metric entropy of $A$ at resolution $\varepsilon$.
\end{definition}

Let $\mathcal X:=\supp(\pdata)$.
We characterize the intrinsic dimension of $\pdata$ through the metric entropy of its support $\mathcal X$.

\begin{assumption}[Dimension defined through metric entropy]
\label{ass:entropy}
Let $k\ge2$.
For some fixed constants $C_0,C_{\mathrm{cov}}>0$, the covering number at resolution $\varepsilon_0=k^{-C_0}$ satisfies
\begin{equation*}
    \log N_{\mathrm{cov}}(\mathcal X,\norm{\cdot},\varepsilon_0)
    \le C_{\mathrm{cov}}k\log(1/\varepsilon_0)
\end{equation*}
\end{assumption}

\begin{assumption}[Bounded support]
\label{ass:support}
For some fixed constant $C_R>0$, the support radius satisfies
\begin{equation*}
    \sup_{x\in\mathcal X}\norm{x}\le R,
    \qquad R\le k^{C_R}
\end{equation*}
\end{assumption}

\Cref{ass:entropy} constrains the covering number at the single resolution $\varepsilon_0$.
It requires neither that the support have topological dimension $k$ nor that a similar covering-number bound hold at all resolutions.
\Cref{ass:support} allows the support radius to grow polynomially in $k$ with any fixed exponent.

\Cref{ass:support} yields a global Lipschitz bound for the posterior mean.
\begin{lemma}
    \label{lem:regularity of score}
    Under \Cref{ass:support}, for every $t>0$ and $x,y\in\R^d$,
    \begin{align}
        \norm{\mu_t(x)-\mu_t(y)}
        &\le\frac{e^{-t}R^2}{\sigma_t^2}\norm{x-y}
        \label{eq:posterior-lipschitz}
    \end{align}
\end{lemma}
This follows from \citet[Lemma~3]{beyler2025convergence}, after rescaling their Gaussian noising process to the Ornstein--Uhlenbeck parametrization.

Examples satisfying this metric-entropy condition include bounded subsets of $k$-dimensional linear subspaces and compact $k$-dimensional manifolds with suitable covering bounds.
\citet[Section~4.1.1]{huang2026optimal} discuss specific examples and their assumptions.
The covering condition also accommodates singular targets and more general supports.

\subsection{Assumptions on the time discretization}
\label{sec:time-discretization}

We stop the sampler on the reverse-time grid \eqref{eq:grid} at $t_N=T-\delta$, with $\delta>0$, because the reverse-time coefficients can become singular as $t$ approaches $T$.
\Cref{thm:main} bounds the distance to $\Law(X_\delta)$.
\Cref{cor:overall-W2} adds the early stopping error to obtain a bound relative to $\pdata$.

Let $\kappa$ be the smallest nonnegative constant such that
\begin{equation}
    t_{n+1}-t_n\le\kappa\min\{1,T-t_n\},
    \qquad 0\le n\le N-1
    \label{eq:mesh-assumption}
\end{equation}
Condition \eqref{eq:mesh-assumption} controls the absolute step size when $T-t_n\ge1$ and the step size relative to $T-t_n$ when $T-t_n<1$.
We use it to control the local discretization errors across the grid.

For example, we take a two-stage grid that is initially uniform and has geometrically decreasing remaining times near the endpoint.
For $T>1$ and $0<\delta<1$, the construction in \citet[Corollary~1 and Appendix~D]{benton2024nearly} gives, for sufficiently large $N$,
\begin{equation}
    \kappa\asymp
    \frac{T+\log(1/\delta)}{N}
    \label{eq:two-stage-kappa}
\end{equation}
Thus $\kappa$ is of order $N^{-1}$ for fixed $T$ and $\delta$.

\subsection{Assumptions on the score function}
Several $W_2$ analyses impose a mean-square score error bound along a sampling process \citep{gao2025wasserstein,bruno2025wasserstein,yu2025advancing}.
For the sampler in this paper, the corresponding error would be
\begin{align*}
    \E\left[
        \norm{
            s_{T-t_n}(\hat Y_{t_n})
            -\hat s_{T-t_n}(\hat Y_{t_n})
        }^2
    \right]
    \notag
\end{align*}
With this choice of error, a coupling proof can use regularity of the true score to control the propagation of earlier errors.
In this paper we measure the error under the forward marginal at time $T-t_n$,
\begin{equation*}
    \E\left[
    \norm{s_{T-t_n}(X_{T-t_n})-
    \hat s_{T-t_n}(X_{T-t_n})}^2
    \right]
\end{equation*}

At this noise level, the population denoising score matching objective differs from this quantity by an additive term independent of the learned score \citep{vincent2011connection,song2021score}.
To propagate the errors in our coupling, we impose the Lipschitz condition on the learned posterior mean stated in \Cref{ass:lipschitz}.

Establishing such error bounds for a given training procedure requires a separate analysis.
See \citet{beyler2025convergence} and \citet[Section~2.2]{koike2026wasserstein} for related discussion.
Following \citet[Assumption~3]{huang2026optimal}, we bound the sum of the forward-marginal mean-square errors weighted by the step sizes.
\begin{assumption}
    \label{ass:score}
    For some $\scoreerr\ge0$, the time-weighted mean-square score error satisfies
    \begin{equation*}
        \sum_{n=0}^{N-1}(t_{n+1}-t_n)
        \E\left[
        \norm{s_{T-t_n}(X_{T-t_n})-
        \hat s_{T-t_n}(X_{T-t_n})}^2
        \right]\le\scoreerr^2<\infty
    \end{equation*}
\end{assumption}
\begin{assumption}
    \label{ass:lipschitz}
    The posterior mean estimator $\hat\mu_t$ in \eqref{eq:muhat} satisfies the same Lipschitz bound as the true posterior mean in \Cref{lem:regularity of score}.
    Specifically, for every $t\in[\delta,T]$ and $x,y\in\R^d$,
    \begin{equation}
        \norm{\hat\mu_t(x)-\hat\mu_t(y)}
        \le\frac{e^{-t}R^2}{\sigma_t^2}\norm{x-y}
        \label{eq:learned-posterior-lipschitz}
    \end{equation}
\end{assumption}
\section{Main results}
\label{sec:main}

For $u>0$, define the Gaussian-channel signal-to-noise ratio (SNR) by
\begin{equation}
    \gamma(u):=\frac{e^{-2u}}{\sigma_u^2}
    =\frac{1-\sigma_u^2}{\sigma_u^2}
    =\frac{1}{e^{2u}-1}
    \label{eq:gamma}
\end{equation}
This function is decreasing and satisfies $\gamma(u)\le1/(2u)$.

\begin{theorem}[Wasserstein bound at the early stopping time]
\label{thm:main}
Suppose that the assumptions of \Cref{sec:assumptions} hold.
Let $T>0$ and $k\ge2$.
Assume that, for a fixed constant $C_\delta>0$,
\begin{equation}
    k^{-C_\delta}\le\delta<T,
    \qquad
    \kappa\le0.9,
    \qquad
    2C_0>C_\delta
    \label{eq:poly-regime}
\end{equation}
Then there exists a constant $C>0$, depending only on the fixed constants in the assumptions, such that
\begin{align}
\Wtwo\bigl(\Law(Y_{t_N}),\Law(\widetilde Y_N)\bigr)
\le{}&e^{R^2\gamma(\delta)}
\Biggl[
\frac{e^{-(2T-\delta)}}{\sigma_T^2}
\left\{\E\left[\norm{X_0}^2\right]+e^{-2T}d\right\}^{1/2}+(1+e^\kappa)\scoreerr
+C\kappa\sqrt{k\log k}\Biggr]
\label{eq:post-early-stopping-bound}
\end{align}
The three terms in brackets bound the contributions of Gaussian initialization, score estimation, and time discretization, respectively.
\end{theorem}

\begin{corollary}[Overall Wasserstein bound]
\label{cor:overall-W2}
Under the assumptions of \Cref{thm:main}, with the same constant $C$,
\begin{align}
\Wtwo\bigl(\pdata,\Law(\widetilde Y_N)\bigr)
\le{}&e^{R^2\gamma(\delta)}
\Biggl[
\frac{e^{-(2T-\delta)}}{\sigma_T^2}
\left\{\E\left[\norm{X_0}^2\right]+e^{-2T}d\right\}^{1/2}
+(1+e^\kappa)\scoreerr
+C\kappa\sqrt{k\log k}\Biggr]
\notag\\
&+\left\{(1-e^{-\delta})^2\E\left[\norm{X_0}^2\right]
+\sigma_\delta^2d\right\}^{1/2}
\label{eq:overall-W2-bound}
\end{align}
The last term on the right-hand side is the early stopping error.
\end{corollary}

The proof of \Cref{thm:main} is given in \Cref{sec:proof}, and the proof of \Cref{cor:overall-W2} in \Cref{app:overall-W2}.

\begin{remark}[Convergence rates and dimension dependence]
For fixed $R$, $\delta$, and $d$, the initialization term in \eqref{eq:post-early-stopping-bound} decays as $O(e^{-2T})$ as $T\to\infty$.
The score estimation term is linear in $\scoreerr$.
The time-discretization term is at most $Ce^{R^2\gamma(\delta)}\kappa\sqrt{k\log k}$.
In particular, for the two-stage grid in \Cref{sec:time-discretization}, for which \eqref{eq:two-stage-kappa} holds, the time-discretization term is
\[
    O\!\left(\frac{T+\log(1/\delta)}{N}\sqrt{k\log k}\right)
\]
for fixed $R$, $T$, $\delta$, and $k$, so it decays as $O(N^{-1})$.
The time-discretization bound has no explicit dependence on the ambient dimension.
The ambient dimension appears in the initialization term in \eqref{eq:post-early-stopping-bound} and in the early stopping term in \eqref{eq:overall-W2-bound}.
\end{remark}

\begin{remark}[Role of {\hyperref[eq:poly-regime]{assumption~(\ref*{eq:poly-regime})}}]
The conditions $\delta\ge k^{-C_\delta}$ and $2C_0>C_\delta$ link the covering resolution $\varepsilon_0=k^{-C_0}$ to the early stopping time.
They imply $\gamma(\delta)\varepsilon_0^2\le\frac12 k^{C_\delta-2C_0}=O(1)$, so the covering argument gives $I(X_0;X_\delta)=O(k\log k)$.
The restriction $\kappa\le0.9$ ensures $e^{2\kappa}/(1-\kappa)-1\lesssim\kappa$.
\citet[Assumption~1 and Theorem~2]{huang2026optimal} use analogous restrictions on the step sizes, the early stopping time, and the covering resolution.
\end{remark}

\begin{remark}[Early stopping time and the stability factor]
The early stopping term in \eqref{eq:overall-W2-bound} is at most
\[
    \sqrt{\delta^2R^2+2\delta d}
\]
which is $O(\sqrt{\delta})$ as $\delta\downarrow0$ for fixed $R$ and $d$.
The stability factor obtained by multiplying the one-step Lipschitz bounds in \Cref{lem:Sn-bound} satisfies
\[
    e^{R^2\gamma(\delta)}\le e^{R^2/(2\delta)}
\]
Since $\gamma(\delta)\sim1/(2\delta)$ as $\delta\downarrow0$, this factor grows exponentially in $1/\delta$ for fixed $R>0$.
Similar exponential factors appear in \citet[Theorem~1]{debortoli2022manifold} for data supported on a compact manifold and in \citet[Proposition~12]{beyler2025convergence} for distributions with bounded support.
Additional structure on the data distribution may help sharpen the stability estimate.
\end{remark}

\section{Proof of the theorem on the Wasserstein distance}
\label{sec:proof}
The proof consists of two steps.
\par\smallskip\noindent\textbf{Step 1: Error decomposition and propagation.}\enspace
We use a synchronous coupling and the posterior-mean martingale to obtain an orthogonal decomposition of the one-step error. A quadratic discrete Gronwall inequality then controls the accumulated error.

\par\smallskip\noindent\textbf{Step 2: Bounding the error terms.}\enspace
We bound the initialization and score estimation terms directly. We control the discretization remainder using the posterior covariance, the I--MMSE identity, and a covering-number bound on mutual information.

\subsection{Synchronous coupling and error decomposition}
Let $\{X_t\}_{t\in[0,T]}$ be the Ornstein--Uhlenbeck process solving \eqref{eq:forward-sde}, and consider $Y_t:=X_{T-t}$ ($t\in[0,T]$).
Since the initial distribution $q_T=\Law(Y_0)$ is absolutely continuous and has a finite second moment, Brenier's theorem \citep[Theorem~9.4]{villani2009optimal} gives a Borel-measurable optimal transport map $\mathcal T_T:\R^d\to\R^d$ from $q_T$ to $\mathcal{N}(0,I_d)$.

We drive the interpolation $\hat Y$ in \eqref{eq:interpolation} by the same Brownian motion $B$ as $Y$ and choose the initial condition
\begin{equation}
    \begin{gathered}
        \hat Y_0:=\mathcal T_T(Y_0),
        \qquad \hat Y_0\sim\N(0,\Id),\\
        \E\left[\norm{Y_0-\hat Y_0}^2\right]
        =W_2^2(q_T,\N(0,\Id))
    \end{gathered}
    \label{eq:explicit-initial-coupling}
\end{equation}
\Cref{prop:interpolation} and $Y_{t_N}=X_\delta$ give
\begin{equation}
    \Wtwo\bigl(\Law(X_\delta),\Law(\widetilde Y_N)\bigr)
    \le\left(\E\left[\norm{Y_{t_N}-\hat Y_{t_N}}^2\right]\right)^{1/2}
    \label{eq:optimal-initial-cost}
\end{equation}
Thus, it suffices to bound the mean-square error on the right-hand side.

On each grid interval, we apply the variation-of-constants formula to both processes.
Their stochastic integrals coincide, so subtracting the two representations gives the error decomposition below.
\Cref{app:error-decomposition} gives the details.

\begin{lemma}
    \label{lem:error-decomposition}
    For each $n=0,\ldots,N-1$, we can write
    \begin{equation*}
        Y_{t_{n+1}}-\hat Y_{t_{n+1}}=S_n+R_n
    \end{equation*}
    where
    \begin{equation*}
        \begin{aligned}
            S_n:={}&e^{-(t_{n+1}-t_n)}
            \frac{\sigma_{T-t_{n+1}}^2}{\sigma_{T-t_n}^2}
            \bigl(Y_{t_n}-\hat Y_{t_n}\bigr)\\
            &+\frac{e^{-(T-t_{n+1})}\{1-e^{-2(t_{n+1}-t_n)}\}}
            {\sigma_{T-t_n}^2}
            \bigl\{\hat\mu_{T-t_n}(Y_{t_n})
            -\hat\mu_{T-t_n}(\hat Y_{t_n})\bigr\}\\
            &+e^{t_{n+1}-t_n}\{1-e^{-2(t_{n+1}-t_n)}\}
            \bigl\{s_{T-t_n}(Y_{t_n})-\hat s_{T-t_n}(Y_{t_n})\bigr\},\\[1ex]
            R_n:={}&\int_{t_n}^{t_{n+1}}
            e^{-(t_{n+1}-u)}
            \frac{\sigma_{T-t_{n+1}}^2}{\sigma_{T-u}^2}
            \frac{2e^{-(T-u)}}{\sigma_{T-u}^2}\times
            \bigl\{\mu_{T-u}(Y_u)-\mu_{T-t_n}(Y_{t_n})\bigr\}\dd u
        \end{aligned}
    \end{equation*}
\end{lemma}
For $0\le t\le t_N$, let $\mathcal F_t$ be the completion of $\sigma(Y_0)\vee\sigma\{B_s:0\le s\le t\}$.
By \eqref{eq:tweedie} and \Cref{lem:regularity of score}, the reverse drift is uniformly Lipschitz in space on $[0,t_N]$.
Thus $Y$ is the unique strong solution of \eqref{eq:reverse-sde} on this interval and is adapted to $(\mathcal F_t)$.
Equation \eqref{eq:reverse-sde} recovers $B$ from $Y$, so $(\mathcal F_t)$ is the completed natural filtration of $Y$.
By construction, $Y_{t_n}$, $\hat Y_{t_n}$, and $S_n$ are $\mathcal F_{t_n}$-measurable.

\begin{lemma}[Reverse-time posterior mean martingale]
\label{lem:martingale}
The process $\bigl(\mu_{T-t}(Y_t)\bigr)_{0\le t\le t_N}$ is a square-integrable martingale with respect to $(\mathcal F_t)$.
For $0\le s\le t\le t_N$,
\begin{equation}
    \E\left[
        \norm{\mu_{T-t}(Y_t)-\mu_{T-s}(Y_s)}^2
    \right]
    =
    \E\left[\Tr\Sigma_{T-s}(Y_s)\right]
    -
    \E\left[\Tr\Sigma_{T-t}(Y_t)\right]
    \label{eq:martingale-isometry}
\end{equation}
\end{lemma}

The martingale property follows from \citet[Lemma~12]{potaptchik2024linear}, and \eqref{eq:martingale-isometry} follows from \citet[Lemma~9]{huang2026optimal}.

\Cref{lem:martingale} and the representation of $R_n$ in \Cref{lem:error-decomposition} give
\begin{align*}
\E\left[R_n\mid\mathcal F_{t_n}\right]
={}&\int_{t_n}^{t_{n+1}}
 e^{-(t_{n+1}-u)}
 \frac{\sigma_{T-t_{n+1}}^2}{\sigma_{T-u}^2}
 \frac{2e^{-(T-u)}}{\sigma_{T-u}^2}
 \E\left[\mu_{T-u}(Y_u)-\mu_{T-t_n}(Y_{t_n})
       \,\middle|\,\mathcal F_{t_n}\right]\dd u
=0
\label{eq:Rn-centered}
\end{align*}
Since $S_n$ is $\mathcal F_{t_n}$-measurable and $\E[R_n\mid\mathcal F_{t_n}]=0$, the tower property gives
\[
    \E\left[\ip{S_n}{R_n}\right]
    =\E\left[\ip{S_n}{\E[R_n\mid\mathcal F_{t_n}]}\right]=0
\]
Expanding the squared norm of the decomposition in \Cref{lem:error-decomposition} and taking expectations gives the orthogonal decomposition
\begin{equation}
    \E\left[\norm{Y_{t_{n+1}}-\hat Y_{t_{n+1}}}^2\right]
    =\E\left[\norm{S_n}^2\right]+\E\left[\norm{R_n}^2\right]
    \label{eq:orthogonal-split}
\end{equation}

The next lemma bounds the mean-square contribution of $S_n$.
\Cref{app:Sn-bound} gives the proof.

\begin{lemma}[Bound on $S_n$]
\label{lem:Sn-bound}
Under \Cref{ass:lipschitz}, the term $S_n$ in \Cref{lem:error-decomposition} satisfies, for every $n=0,\ldots,N-1$,
\begin{align}
    \left(\E\left[\norm{S_n}^2\right]\right)^{1/2}
    \le{}&e^{-(t_{n+1}-t_n)}
      \frac{\sigma_{T-t_{n+1}}^2}{\sigma_{T-t_n}^2}
      \exp\left\{R^2\bigl[\gamma(T-t_{n+1})-\gamma(T-t_n)\bigr]\right\}
\times
      \left(\E\left[\norm{Y_{t_n}-\hat Y_{t_n}}^2\right]\right)^{1/2}
      \notag\\
    &+e^{t_{n+1}-t_n}\{1-e^{-2(t_{n+1}-t_n)}\}
    \left(\E\left[
        \norm{s_{T-t_n}(X_{T-t_n})-
        \hat s_{T-t_n}(X_{T-t_n})}^2
    \right]\right)^{1/2}
    \label{eq:Sn-bound}
\end{align}
\end{lemma}

We propagate the one-step bound across the time grid using the following quadratic discrete Gronwall inequality.
Related bounds appear in \citet[Lemma~4.4]{koike2026wasserstein} and \citet[Lemma~11]{arsenyan2025assessing}.
\begin{lemma}[Quadratic discrete Gronwall inequality]
\label{lem:discrete}
Suppose that $x_n,B_n,C_n\ge0$ and $A_n\in\R$ satisfy
\begin{equation}
    x_{n+1}^2\le(e^{A_n}x_n+B_n)^2+C_n^2
    \label{eq:discrete-hyp}
\end{equation}
Then
\begin{equation}
    x_{n+1}\le e^{\sum_{i=0}^nA_i}x_0
    +\sum_{j=0}^n e^{\sum_{i=j+1}^nA_i}B_j
    +\left\{\sum_{j=0}^n e^{2\sum_{i=j+1}^nA_i}C_j^2\right\}^{1/2}
\label{eq:discrete-conclusion}
\end{equation}
\end{lemma}
This follows by induction using Minkowski's inequality.

Applying \Cref{lem:discrete} to \eqref{eq:orthogonal-split} and \eqref{eq:Sn-bound} gives the following bound.
\begin{align}
    \left(\E\left[\norm{Y_{t_N}-\hat Y_{t_N}}^2\right]\right)^{1/2}
    \le{}&e^{R^2\gamma(\delta)}\Biggl[
       \frac{e^{-(T-\delta)}}{\sigma_T^2}
       \left(\E\left[\norm{Y_0-\hat Y_0}^2\right]\right)^{1/2}
       \notag\\
    &\quad+\sum_{j=0}^{N-1}\Biggl[
       e^{-(t_N-t_{j+1})}e^{t_{j+1}-t_j}
       \{1-e^{-2(t_{j+1}-t_j)}\}\notag\\
    &\qquad\qquad\times
       \left(\E\left[
        \norm{s_{T-t_j}(X_{T-t_j})-
        \hat s_{T-t_j}(X_{T-t_j})}^2
    \right]\right)^{1/2}\Biggr]\notag\\
    &\quad+\left\{\sum_{j=0}^{N-1}e^{-2(t_N-t_{j+1})}
       \E\left[\norm{R_j}^2\right]\right\}^{1/2}\Biggr]
    \label{eq:global-recursion}
\end{align}

\subsection{Bounding and combining the error terms}
\label{sec:error-estimates}

We bound each of the three error terms on the right-hand side of \eqref{eq:global-recursion}.

\paragraph{Initialization error}
Let $Z\sim\N(0,\Id)$ be independent of $X_0$. The pair $(e^{-T}X_0+\sigma_TZ,Z)$ is a coupling of $q_T$ and $\N(0,\Id)$. By the optimality of the coupling in \eqref{eq:explicit-initial-coupling},
\begin{align}
    \E\left[\norm{Y_0-\hat Y_0}^2\right]
    &=
    W_2^2(q_T,\mathcal{N}(0,I_d))\notag\\
    &\le
    \E\left[
        \norm{e^{-T}X_0+\sigma_TZ-Z}^2
    \right]\notag\\
    &=
    e^{-2T}\E\left[\norm{X_0}^2\right]
    +(1-\sigma_T)^2d
\label{eq:delta0-bound}
\end{align}

Since $1-\sigma_T\le1-\sigma_T^2=e^{-2T}$, \eqref{eq:delta0-bound} gives
\begin{align*}
    \frac{e^{-(T-\delta)}}{\sigma_T^2}
    \left(\E\left[\norm{Y_0-\hat Y_0}^2\right]\right)^{1/2}
    &\le\frac{e^{-(T-\delta)}}{\sigma_T^2}
      \left\{e^{-2T}\E\left[\norm{X_0}^2\right]+e^{-4T}d\right\}^{1/2}\\
    &=\frac{e^{-(2T-\delta)}}{\sigma_T^2}
      \left\{\E\left[\norm{X_0}^2\right]+e^{-2T}d\right\}^{1/2}
\end{align*}

\paragraph{Score-estimation error}
We use the following identity to bound the contribution of score estimation error.
\begin{align*}
&e^{-(t_N-t_{j+1})}e^{t_{j+1}-t_j}
 \{1-e^{-2(t_{j+1}-t_j)}\}=(1+e^{t_{j+1}-t_j})
 \int_{t_j}^{t_{j+1}}e^{-(t_N-u)}\dd u
\end{align*}
Here, $t_{j+1}-t_j\le\kappa$, and
\[
    \sum_{j=0}^{N-1}\int_{t_j}^{t_{j+1}}e^{-(t_N-u)}\dd u
    =1-e^{-t_N}\le1
\]
while $u\le t_N$ gives
\[
    \int_{t_j}^{t_{j+1}}e^{-(t_N-u)}\dd u
    \le t_{j+1}-t_j
\]
Therefore, the Cauchy--Schwarz inequality and \Cref{ass:score} yield
\begin{align*}
&\sum_{j=0}^{N-1}\Biggl[
 e^{-(t_N-t_{j+1})}e^{t_{j+1}-t_j}
 \{1-e^{-2(t_{j+1}-t_j)}\}\\
&\qquad\quad\times
 \left(\E\left[
     \norm{s_{T-t_j}(X_{T-t_j})-
     \hat s_{T-t_j}(X_{T-t_j})}^2
 \right]\right)^{1/2}\Biggr]\le(1+e^\kappa)\scoreerr
\end{align*}

\paragraph{Time-discretization error}
The time-discretization term in \eqref{eq:global-recursion} comes from the local remainders $R_n$.
Since the weights $e^{-2(t_N-t_{j+1})}$ are at most $1$, it suffices to bound $\sum_{n=0}^{N-1}\E[\norm{R_n}^2]$.
For $u\in[\delta,T]$, define $V(u):=\E[\Tr\Sigma_u(X_u)]$.
By \Cref{lem:martingale} and $Y_t=X_{T-t}$, $V$ is nondecreasing in forward time.
Let $\dd V$ denote its Lebesgue--Stieltjes measure.
The next lemma bounds the sum of the local mean-square remainders by integrals with respect to $\dd V$.

\begin{lemma}[Local remainders and posterior covariance]
\label{lem:remainder}
Under the assumptions of \Cref{thm:main}, the local remainder terms $R_n$ in \Cref{lem:error-decomposition} satisfy
\begin{equation}
    \sum_{n=0}^{N-1}\E\left[\norm{R_n}^2\right]
    \le2\kappa\sum_{n=0}^{N-1}
    \int_{(T-t_{n+1},T-t_n]}
    \bigl\{\gamma(T-t_{n+1})-\gamma(v)\bigr\}\dd V(v)
    \label{eq:Rn-by-T2}
\end{equation}
\end{lemma}
\begin{proof}
Integration by parts in the representation of $R_n$ in \Cref{lem:error-decomposition} gives
\[
    R_n=\int_{t_n}^{t_{n+1}}
       \frac{e^{-(T-t_{n+1})}
       \{1-e^{-2(t_{n+1}-t)}\}}{\sigma_{T-t}^2}
       \,\mathrm{d}\bigl(\mu_{T-t}(Y_t)\bigr)
\]
By \Cref{lem:martingale}, the integrator $\bigl(\mu_{T-t}(Y_t)\bigr)_{0\le t\le t_N}$ is a square-integrable martingale.
It\^o's isometry, \eqref{eq:martingale-isometry}, and the definition of $\gamma$ give
\begin{align*}
    \E\left[\norm{R_n}^2\right]
    &=\int_{(T-t_{n+1},T-t_n]}
       \frac{\{\gamma(T-t_{n+1})-\gamma(v)\}^2}
       {\gamma(T-t_{n+1})\{1+\gamma(T-t_{n+1})\}}\dd V(v)\\
    &\le2(t_{n+1}-t_n)
       \int_{(T-t_{n+1},T-t_n]}
       \{\gamma(T-t_{n+1})-\gamma(v)\}\dd V(v)
\end{align*}
Summing and using $t_{n+1}-t_n\le\kappa$ gives \eqref{eq:Rn-by-T2}.
The details of the calculation are deferred to \Cref{app:remainder-local}.
\end{proof}

To bound the right-hand side of \eqref{eq:Rn-by-T2}, we first use the mesh condition \eqref{eq:mesh-assumption} to control $\gamma(T-t_{n+1})-\gamma(v)$ by a multiple of $\gamma(v)$.

\begin{lemma}[Control of the change in $\gamma$ under time discretization]
\label{lem:relative-SNR}
Under the assumptions of \Cref{thm:main}, the following holds for every $n=0,\ldots,N-1$:
\begin{equation}
    \gamma(T-t_{n+1})-\gamma(v)
    \le
    \left(\frac{e^{2\kappa}}{1-\kappa}-1\right)\gamma(v),
    \qquad v\in[T-t_{n+1},T-t_n]
    \label{eq:relative-SNR-control}
\end{equation}
Consequently,
\begin{align}
    &\sum_{n=0}^{N-1}
    \int_{(T-t_{n+1},T-t_n]}
    \bigl\{\gamma(T-t_{n+1})-\gamma(v)\bigr\}\dd V(v)\le
    \left(\frac{e^{2\kappa}}{1-\kappa}-1\right)
    \int_\delta^T\gamma(v)\dd V(v)
    \label{eq:T2-SNR-budget}
\end{align}
Moreover, when $\kappa\le0.9$, we have $e^{2\kappa}/(1-\kappa)-1\lesssim\kappa$.
\end{lemma}
\begin{proof}
To bound $\gamma(T-t_{n+1})/\gamma(v)$, we integrate the logarithmic derivative
\[
    -\frac{\dd}{\dd r}\log\gamma(r)
    =\frac{2}{1-e^{-2r}}
    \le2+\frac1r
\]
Condition \eqref{eq:mesh-assumption} implies both $t_{n+1}-t_n\le\kappa$ and $t_{n+1}-t_n\le\kappa(T-t_n)$.
Thus, for $v\in[T-t_{n+1},T-t_n]$, we have $v-(T-t_{n+1})\le\kappa$ and $T-t_{n+1}\ge(1-\kappa)(T-t_n)\ge(1-\kappa)v$, so
\begin{align*}
    \log\frac{\gamma(T-t_{n+1})}{\gamma(v)}
    &\le2\{v-(T-t_{n+1})\}
       +\log\frac{v}{T-t_{n+1}}\le2\kappa+\log\frac1{1-\kappa}
\end{align*}
Exponentiating gives \eqref{eq:relative-SNR-control}.
Integrating over each time interval with respect to $\dd V$ and summing gives \eqref{eq:T2-SNR-budget}.
The mean value theorem gives the stated bound in terms of $\kappa$.
\end{proof}

We now use the I--MMSE identity to bound the remaining Stieltjes integral in \eqref{eq:T2-SNR-budget} by mutual information.

\begin{lemma}[Integral bound via I--MMSE]
\label{lem:information-budget}
Under the assumptions of \Cref{thm:main}, the following holds:
\begin{equation}
    \int_\delta^T\gamma(u)\dd V(u)
    \le2I(X_0;X_\delta)
    \label{eq:integrated-budget-information}
\end{equation}
\end{lemma}
\begin{proof}
By \eqref{eq:forward-marginal}, $X_u/\sigma_u$ is a Gaussian-channel observation of $X_0$ at signal-to-noise ratio $\gamma(u)$.
Thus $V(u)$ is the MMSE for estimating $X_0$ from this observation.
By the I--MMSE identity \citep[Theorem~3.14]{polyanskiy2025information} and the chain rule, for almost every $u\in[\delta,T]$,
\[
    \frac{\dd}{\dd u}I(X_0;X_u)
    =\frac12V(u)\gamma'(u)
\]
Integrating by parts with this identity gives
\begin{align*}
    \int_\delta^T\gamma(u)\dd V(u)
    ={}&\gamma(T)V(T)-\gamma(\delta)V(\delta)+2\{I(X_0;X_\delta)-I(X_0;X_T)\}
\end{align*}
The Gaussian-channel MMSE is nonincreasing in the signal-to-noise ratio \citep[Theorem~3.14]{polyanskiy2025information}.
Integrating the I--MMSE identity from $0$ to $\gamma(T)$ and using this monotonicity gives $\gamma(T)V(T)\le2I(X_0;X_T)$.
This endpoint estimate and $\gamma(\delta)V(\delta)\ge0$ give \eqref{eq:integrated-budget-information}.
\Cref{app:information-budget} provides the details.
\end{proof}
Combining \Cref{lem:relative-SNR,lem:information-budget} gives
\begin{align}
    &\sum_{n=0}^{N-1}
    \int_{(T-t_{n+1},T-t_n]}
    \bigl\{\gamma(T-t_{n+1})-\gamma(v)\bigr\}\dd V(v)\le
    2\left(\frac{e^{2\kappa}}{1-\kappa}-1\right)
    I(X_0;X_\delta)
    \label{eq:T2-mutual-information}
\end{align}

Finally, we bound the mutual information using the metric entropy of the data support.

\begin{lemma}[Control of mutual information by metric entropy]
\label{lem:covering-information}
Under the assumptions of \Cref{thm:main}, the following holds:
\begin{equation}
    I(X_0;X_\delta)
    \le
    \inf_{r>0}
    \left\{
       \log N_{\mathrm{cov}}(\mathcal X,\norm{\cdot},r)
       +\frac{\gamma(\delta)r^2}{2}
    \right\}
    \label{eq:T2-entropy-envelope}
\end{equation}
In particular, choosing $r=\varepsilon_0=k^{-C_0}$ and using \Cref{ass:entropy} and $2C_0>C_\delta$, we obtain $I(X_0;X_\delta)\le Ck\log k$.
\end{lemma}
\begin{proof}
Fix $r>0$ and let $M=N_{\mathrm{cov}}(\mathcal X,\norm{\cdot},r)$.
\Cref{ass:support} implies $M<\infty$.
By the definition of the covering number, choose $x_1^\star,\ldots,x_M^\star\in\R^d$ such that $\mathcal X\subset\bigcup_{j=1}^M B(x_j^\star,r)$.
We define $j:\R^d\to\{1,\ldots,M\}$ by letting $j(x)$ be the index of the point $x_i^\star$ closest to $x$, with ties broken in favor of the smallest index.
This function is measurable, and setting $J:=j(X_0)$ gives $\norm{X_0-x_J^\star}\le r$ almost surely.
Let $H(J)$ denote the Shannon entropy of $J$, let $\lambda:=\gamma(\delta)$, and, for $G\sim\N(0,\Id)$ independent of $X_0$, set $Z_s:=\sqrt{s}\,X_0+G$ for $s\ge0$.
By \eqref{eq:forward-marginal} and \eqref{eq:gamma},
\[
    (X_0,X_\delta/\sigma_\delta)
    \overset{\mathrm d}=(X_0,Z_\lambda)
\]
Since $J$ is a function of $X_0$, the invariance of mutual information under rescaling and the chain rule \citep[Theorem~3.7]{polyanskiy2025information}, together with
$I(J;Z_\lambda)\le H(J)\le\log M$ \citep[Theorems~3.4 and 1.4]{polyanskiy2025information}, yield
\begin{align*}
    I(X_0;X_\delta)
    &=I(J;Z_\lambda)+I(X_0;Z_\lambda\mid J)\le\log M+I(X_0;Z_\lambda\mid J)
\end{align*}

Because $J$ is a measurable function of $X_0$ and $G$ is independent of $X_0$, the conditional law of $G$ given $J=j$ is standard Gaussian, and $G$ and $X_0$ are conditionally independent given $J=j$, for every $j$ with $\Pp(J=j)>0$.
Applying the I--MMSE identity \citep[Theorem~3.14]{polyanskiy2025information} again to each conditional distribution and averaging over $J$ gives
\begin{align*}
    I(X_0;Z_\lambda\mid J)
    &=\frac12\int_0^\lambda
      \E\left[\norm{X_0-\E[X_0\mid Z_s,J]}^2\right]\dd s\\
    &\le\frac12\int_0^\lambda
      \E\left[\norm{X_0-x_J^\star}^2\right]\dd s
      \le\frac{\lambda r^2}{2}
\end{align*}
The first inequality uses the fact that conditional expectation minimizes mean-square error. The final inequality uses $\norm{X_0-x_J^\star}\le r$ almost surely, by construction.
Combining these bounds and taking the infimum over $r>0$ proves \eqref{eq:T2-entropy-envelope}.
In particular, with $r=\varepsilon_0=k^{-C_0}$, \Cref{ass:entropy}, \eqref{eq:poly-regime}, and $\gamma(\delta)\le1/(2\delta)$ give
\[
    I(X_0;X_\delta)
    \le C_{\mathrm{cov}}C_0k\log k
       +\frac14 k^{C_\delta-2C_0}
    \lesssim k\log k
\]
\end{proof}

By \eqref{eq:T2-mutual-information}, \Cref{lem:covering-information}, and $e^{2\kappa}/(1-\kappa)-1\lesssim\kappa$, the sum of Stieltjes integrals on the right-hand side of \eqref{eq:Rn-by-T2} is bounded by $C\kappa k\log k$.
Applying \Cref{lem:remainder} therefore gives
\begin{equation}
    \sum_{n=0}^{N-1}\E\left[\norm{R_n}^2\right]
    \le C\kappa^2 k\log k
    \label{eq:remainder-bound}
\end{equation}
Note that this argument produces neither a separate factor of $T$ nor a term of order $\kappa^2N$.

Finally, $e^{-2(t_N-t_{j+1})}\le1$ and \eqref{eq:remainder-bound} yield the following bound for the local remainder terms:
\[
    \left\{\sum_{j=0}^{N-1}e^{-2(t_N-t_{j+1})}
          \E\left[\norm{R_j}^2\right]\right\}^{1/2}
    \le\left\{\sum_{j=0}^{N-1}\E\left[\norm{R_j}^2\right]\right\}^{1/2}
    \le C\kappa\sqrt{k\log k}
\]

\paragraph{Combining the bounds}

Substituting the three estimates into \eqref{eq:global-recursion} and using \eqref{eq:optimal-initial-cost}, we obtain
\[
\begin{aligned}
\Wtwo\bigl(\Law(X_\delta),\Law(\widetilde Y_N)\bigr)
\le{}&\left(\E\left[\norm{Y_{t_N}-\hat Y_{t_N}}^2\right]\right)^{1/2}\\
\le{}&e^{R^2\gamma(\delta)}\Biggl[
\frac{e^{-(2T-\delta)}}{\sigma_T^2}
\left\{\E\left[\norm{X_0}^2\right]+e^{-2T}d\right\}^{1/2}+(1+e^\kappa)\scoreerr
+C\kappa\sqrt{k\log k}\Biggr]
\end{aligned}
\]
This proves \eqref{eq:post-early-stopping-bound} and completes the proof of \Cref{thm:main}.

\clearpage
\appendix

\section*{Appendices}

\section{Proof of the corollary on the overall Wasserstein bound}
\label{app:overall-W2}

\begin{proof}[Proof of \Cref{cor:overall-W2}]
The triangle inequality gives
\begin{align*}
    \Wtwo\bigl(\pdata,\Law(\widetilde Y_N)\bigr)
    \le
    \Wtwo\bigl(\pdata,\Law(X_\delta)\bigr)
    +\Wtwo\bigl(\Law(X_\delta),\Law(\widetilde Y_N)\bigr)
\end{align*}
Coupling $X_0$ and $X_\delta$ through \eqref{eq:forward-marginal} gives
\begin{align*}
    \Wtwo^2\bigl(\pdata,\Law(X_\delta)\bigr)
    &\le
    \E\left[
        \norm{X_0-e^{-\delta}X_0-\sigma_\delta Z}^2
    \right]\notag\\
    &=
    (1-e^{-\delta})^2\E\left[\norm{X_0}^2\right]
    +\sigma_\delta^2d
\end{align*}
Combining this estimate with \Cref{thm:main} proves \eqref{eq:overall-W2-bound} and completes the proof of \Cref{cor:overall-W2}.
\end{proof}

\section{Supplementary proofs for synchronous coupling and error decomposition}
\label{app:synchronous-coupling}

\subsection{Proof of the one-step error decomposition}
\label{app:error-decomposition}

\begin{proof}[Proof of \Cref{lem:error-decomposition}]
Applying the variation-of-constants formula to \eqref{eq:reverse-posterior} on the grid interval $[t_n,t_{n+1}]$ gives
\begin{align*}
Y_{t_{n+1}}
={}&e^{-(t_{n+1}-t_n)}
\frac{\sigma_{T-t_{n+1}}^2}{\sigma_{T-t_n}^2}Y_{t_n}
+\int_{t_n}^{t_{n+1}}
 e^{-(t_{n+1}-u)}
 \frac{\sigma_{T-t_{n+1}}^2}{\sigma_{T-u}^2}
 \frac{2e^{-(T-u)}}{\sigma_{T-u}^2}\mu_{T-u}(Y_u)\dd u\notag\\
&+\sqrt{2}\int_{t_n}^{t_{n+1}}
 e^{-(t_{n+1}-u)}
 \frac{\sigma_{T-t_{n+1}}^2}{\sigma_{T-u}^2}\dd B_u
\end{align*}
Similarly, the interpolation process \eqref{eq:interpolation} admits the following representation:
\begin{align}
\hat Y_{t_{n+1}}
={}&e^{-(t_{n+1}-t_n)}
\frac{\sigma_{T-t_{n+1}}^2}{\sigma_{T-t_n}^2}
\hat Y_{t_n}
+\frac{
    e^{-(T-t_{n+1})}\{1-e^{-2(t_{n+1}-t_n)}\}
}{
    \sigma_{T-t_n}^2
}
\hat\mu_{T-t_n}(\hat Y_{t_n})\notag\\
&+\sqrt{2}\int_{t_n}^{t_{n+1}}
 e^{-(t_{n+1}-u)}
 \frac{\sigma_{T-t_{n+1}}^2}{\sigma_{T-u}^2}\dd B_u
\label{eq:interpolation-solution}
\end{align}
The two processes share the same stochastic integral.
Subtracting their representations gives
\begin{align*}
Y_{t_{n+1}}-\hat Y_{t_{n+1}}
={}&e^{-(t_{n+1}-t_n)}
\frac{\sigma_{T-t_{n+1}}^2}{\sigma_{T-t_n}^2}
\bigl(Y_{t_n}-\hat Y_{t_n}\bigr)\notag\\
&+\int_{t_n}^{t_{n+1}}
 e^{-(t_{n+1}-u)}
 \frac{\sigma_{T-t_{n+1}}^2}{\sigma_{T-u}^2}
 \frac{2e^{-(T-u)}}{\sigma_{T-u}^2}
 \mu_{T-u}(Y_u)\dd u\notag\\
&-\frac{
    e^{-(T-t_{n+1})}\{1-e^{-2(t_{n+1}-t_n)}\}
}{
    \sigma_{T-t_n}^2
}
\hat\mu_{T-t_n}(\hat Y_{t_n})\notag
\end{align*}
Adding and subtracting $\mu_{T-t_n}(Y_{t_n})$ in the drift integral separates the value at the left endpoint from its variation over the interval.
\begin{align*}
Y_{t_{n+1}}-\hat Y_{t_{n+1}}
={}&e^{-(t_{n+1}-t_n)}
\frac{\sigma_{T-t_{n+1}}^2}{\sigma_{T-t_n}^2}
\bigl(Y_{t_n}-\hat Y_{t_n}\bigr)
-\frac{
    e^{-(T-t_{n+1})}\{1-e^{-2(t_{n+1}-t_n)}\}
}{
    \sigma_{T-t_n}^2
}
\hat\mu_{T-t_n}(\hat Y_{t_n})\notag\\
&+\left\{
\int_{t_n}^{t_{n+1}}
 e^{-(t_{n+1}-u)}
 \frac{\sigma_{T-t_{n+1}}^2}{\sigma_{T-u}^2}
 \frac{2e^{-(T-u)}}{\sigma_{T-u}^2}\dd u
\right\}
\times
\mu_{T-t_n}(Y_{t_n})\notag\\
&+\int_{t_n}^{t_{n+1}}
 e^{-(t_{n+1}-u)}
 \frac{\sigma_{T-t_{n+1}}^2}{\sigma_{T-u}^2}
 \frac{2e^{-(T-u)}}{\sigma_{T-u}^2}
\times
\bigl\{
    \mu_{T-u}(Y_u)-\mu_{T-t_n}(Y_{t_n})
\bigr\}\dd u\notag
\end{align*}
The integral multiplying $\mu_{T-t_n}(Y_{t_n})$ evaluates to
\begin{equation}
\int_{t_n}^{t_{n+1}}
 e^{-(t_{n+1}-u)}
 \frac{\sigma_{T-t_{n+1}}^2}{\sigma_{T-u}^2}
 \frac{2e^{-(T-u)}}{\sigma_{T-u}^2}\dd u
 =\frac{e^{-(T-t_{n+1})}\{1-e^{-2(t_{n+1}-t_n)}\}}
 {\sigma_{T-t_n}^2}
\label{eq:kernel-integral}
\end{equation}
We define the local remainder $R_n$ by
\begin{align}
    R_n:=\int_{t_n}^{t_{n+1}}
 e^{-(t_{n+1}-u)}
 \frac{\sigma_{T-t_{n+1}}^2}{\sigma_{T-u}^2}
 \frac{2e^{-(T-u)}}{\sigma_{T-u}^2}
 \times\bigl\{\mu_{T-u}(Y_u)-\mu_{T-t_n}(Y_{t_n})\bigr\}\dd u
\label{eq:Rn}
\end{align}
By \eqref{eq:tweedie} and \eqref{eq:muhat}, the difference between the posterior mean and its estimator at the same point is
\[
    \mu_{T-t_n}(Y_{t_n})-\hat\mu_{T-t_n}(Y_{t_n})
    =e^{T-t_n}\sigma_{T-t_n}^2
      \bigl\{s_{T-t_n}(Y_{t_n})-\hat s_{T-t_n}(Y_{t_n})\bigr\}
\]
Using this identity, we decompose the difference of the posterior means as
\[
\begin{split}
    \mu_{T-t_n}(Y_{t_n})-\hat\mu_{T-t_n}(\hat Y_{t_n})
    ={}&\hat\mu_{T-t_n}(Y_{t_n})-\hat\mu_{T-t_n}(\hat Y_{t_n})\\
    &+\mu_{T-t_n}(Y_{t_n})-\hat\mu_{T-t_n}(Y_{t_n})
\end{split}
\]
Applying \eqref{eq:kernel-integral} and \eqref{eq:Rn} to the difference between the two processes gives
\begin{align}
    Y_{t_{n+1}}-\hat Y_{t_{n+1}}
    ={}&e^{-(t_{n+1}-t_n)}
      \frac{\sigma_{T-t_{n+1}}^2}{\sigma_{T-t_n}^2}
      \bigl(Y_{t_n}-\hat Y_{t_n}\bigr)
      \notag\\
    &+\frac{e^{-(T-t_{n+1})}\{1-e^{-2(t_{n+1}-t_n)}\}}
       {\sigma_{T-t_n}^2}
      \bigl\{\hat\mu_{T-t_n}(Y_{t_n})
       -\hat\mu_{T-t_n}(\hat Y_{t_n})\bigr\}
      \notag\\
    &+e^{t_{n+1}-t_n}\{1-e^{-2(t_{n+1}-t_n)}\}
      \bigl\{s_{T-t_n}(Y_{t_n})-\hat s_{T-t_n}(Y_{t_n})\bigr\}
      +R_n
    \label{eq:error-recursion-vector}
\end{align}
Let $S_n$ be the sum of the first three terms in \eqref{eq:error-recursion-vector}.
Their bounds use the exact coefficient in the first term, the Lipschitz bound on the estimator in the second, and the score error in the third.
\end{proof}

\subsection{Proof of the bound on \texorpdfstring{$S_n$}{Sn}}
\label{app:Sn-bound}

\begin{proof}[Proof of \Cref{lem:Sn-bound}]
We bound the first two terms of $S_n$ together.
The triangle inequality and \eqref{eq:learned-posterior-lipschitz} give
\begin{align*}
    \norm{S_n}
    \le{}&\left[
     e^{-(t_{n+1}-t_n)}\frac{\sigma_{T-t_{n+1}}^2}{\sigma_{T-t_n}^2}
     +\frac{e^{-(T-t_{n+1})}\{1-e^{-2(t_{n+1}-t_n)}\}}
            {\sigma_{T-t_n}^2}
      \frac{e^{-(T-t_n)}R^2}{\sigma_{T-t_n}^2}
    \right]\norm{Y_{t_n}-\hat Y_{t_n}}\\
    &+e^{t_{n+1}-t_n}\{1-e^{-2(t_{n+1}-t_n)}\}
      \norm{s_{T-t_n}(Y_{t_n})-\hat s_{T-t_n}(Y_{t_n})}
\end{align*}
By \eqref{eq:gamma},
\begin{align*}
    \gamma(T-t_{n+1})-\gamma(T-t_n)
    &=\frac{e^{-2(T-t_{n+1})}-e^{-2(T-t_n)}}
      {\sigma_{T-t_{n+1}}^2\sigma_{T-t_n}^2}\\
    &=\frac{e^{-2(T-t_{n+1})}\{1-e^{-2(t_{n+1}-t_n)}\}}
      {\sigma_{T-t_{n+1}}^2\sigma_{T-t_n}^2}
\end{align*}
Furthermore, since $e^{t_{n+1}-t_n}e^{-(T-t_n)}=e^{-(T-t_{n+1})}$, the expression in brackets above equals
\[
 e^{-(t_{n+1}-t_n)}\frac{\sigma_{T-t_{n+1}}^2}{\sigma_{T-t_n}^2}
 \left[1+R^2\bigl\{\gamma(T-t_{n+1})-\gamma(T-t_n)\bigr\}\right]
\]
Using $1+x\le e^x$, this is bounded by
\[
 e^{-(t_{n+1}-t_n)}\frac{\sigma_{T-t_{n+1}}^2}{\sigma_{T-t_n}^2}
 \exp\left\{R^2\bigl[\gamma(T-t_{n+1})-\gamma(T-t_n)\bigr]\right\}
\]

On the other hand, since $Y_{t_n}=X_{T-t_n}$,
\[
    \E\left[\norm{s_{T-t_n}(Y_{t_n})-\hat s_{T-t_n}(Y_{t_n})}^2\right]
    =\E\left[\norm{s_{T-t_n}(X_{T-t_n})
                 -\hat s_{T-t_n}(X_{T-t_n})}^2\right]
\]
Taking $L^2$ norms in the bound on $\norm{S_n}$ and applying Minkowski's inequality yields \eqref{eq:Sn-bound}.
\end{proof}

\section{Information-theoretic proof of the accumulated remainder bound}
\label{app:remainder}

We provide the details of the calculations omitted from the main text.

\subsection{Reduction of local remainder terms to the decrease in posterior covariance}
\label{app:remainder-local}

\begin{proof}[Proof of \Cref{lem:remainder}]
By \Cref{lem:martingale}, the posterior mean $\mu_{T-t}(Y_t)$ is a square-integrable martingale on $[0,t_N]$.
It is continuous because $Y$ is continuous and the posterior mean is smooth when $T-t\ge\delta>0$.
Replacing the lower limit of integration in \eqref{eq:kernel-integral} by $t$ gives
\[
    \int_t^{t_{n+1}}
    e^{-(t_{n+1}-u)}
    \frac{\sigma_{T-t_{n+1}}^2}{\sigma_{T-u}^2}
    \frac{2e^{-(T-u)}}{\sigma_{T-u}^2}\dd u
    =\frac{e^{-(T-t_{n+1})}
    \{1-e^{-2(t_{n+1}-t)}\}}{\sigma_{T-t}^2}
\]
Differentiating the right-hand side with respect to $t$ gives the negative of the integrand evaluated at $u=t$.
Integration by parts in \eqref{eq:Rn} therefore gives
\[
    R_n=\int_{t_n}^{t_{n+1}}
       \frac{e^{-(T-t_{n+1})}
       \{1-e^{-2(t_{n+1}-t)}\}}{\sigma_{T-t}^2}
       \,\mathrm{d}\bigl(\mu_{T-t}(Y_t)\bigr)
\]
The boundary terms vanish because the deterministic factor is zero at $t_{n+1}$ and the posterior mean increment in \eqref{eq:Rn} is zero at $t_n$.
Since $V$ is nondecreasing and $0\le V(u)\le\E[\norm{X_0}^2]$, its Stieltjes measure $\dd V$ is finite and nonnegative.
By \eqref{eq:martingale-isometry}, the change of variables $v=T-t$ maps the sum of the expected coordinatewise quadratic variation measures of the posterior-mean martingale to $\dd V(v)$.
Applying It\^o's isometry coordinatewise gives
\begin{align}
    \E\left[\norm{R_n}^2\right]
    &=\int_{(T-t_{n+1},T-t_n]}
       \frac{e^{-2(T-t_{n+1})}
       \{1-e^{-2(v-(T-t_{n+1}))}\}^2}{\sigma_v^4}
       \dd V(v)\notag\\
    &=\int_{(T-t_{n+1},T-t_n]}
       \frac{\{\gamma(T-t_{n+1})-\gamma(v)\}^2}
       {\gamma(T-t_{n+1})\{1+\gamma(T-t_{n+1})\}}\dd V(v)
    \label{eq:Rn-pre}
\end{align}
Since $\gamma'=-2\gamma(1+\gamma)$ and $\gamma$ is decreasing,
\begin{align*}
    &\gamma(T-t_{n+1})-\gamma(v)\\
    &\quad=2\int_{T-t_{n+1}}^v\gamma(r)\{1+\gamma(r)\}\dd r\\
    &\quad\le2(t_{n+1}-t_n)
       \gamma(T-t_{n+1})\{1+\gamma(T-t_{n+1})\}
\end{align*}
Consequently, the integrand in \eqref{eq:Rn-pre} is at most $2(t_{n+1}-t_n)\{\gamma(T-t_{n+1})-\gamma(v)\}$.
Applying this bound to \eqref{eq:Rn-pre}, summing over $n$, and using $t_{n+1}-t_n\le\kappa$ from \eqref{eq:mesh-assumption} gives \eqref{eq:Rn-by-T2}.
\end{proof}

\subsection{Integral bound via I--MMSE}
\label{app:information-budget}

\begin{proof}[Proof of \Cref{lem:information-budget}]
Let $G\sim\N(0,\Id)$ be independent of $X_0$.
For $\lambda\ge0$, define the Gaussian channel, its MMSE, and its mutual information by
\begin{align*}
    Z_\lambda&:=\sqrt{\lambda}\,X_0+G,\notag\\
    m(\lambda)
    &:=
    \E\left[
       \norm{
          X_0-\E\left[X_0\mid Z_\lambda\right]
       }^2
    \right],\notag\\
    \mathcal I(\lambda)&:=I(X_0;Z_\lambda)
\end{align*}
By \eqref{eq:forward-marginal}, the following identity holds jointly with $X_0$:
\[
    \frac{X_u}{\sigma_u}
    \overset{\mathrm d}=
    \sqrt{\gamma(u)}\,X_0+G
\]
Scaling an observation by a nonzero constant preserves its generated $\sigma$-algebra and its mutual information with $X_0$ \citep[Theorem~3.7(f)]{polyanskiy2025information}. Hence
\begin{equation}
    V(u)=m(\gamma(u)),
    \qquad
    I(X_0;X_u)=\mathcal I(\gamma(u))
    \label{eq:OU-channel-identification}
\end{equation}

The function $m$ is nonincreasing \citep[Theorem~3.14]{polyanskiy2025information}.
To see this, we take $0\le\lambda_1\le\lambda_2$ with $\lambda_2>0$ and define
\[
    \widetilde Z_{\lambda_1}
    :=
    \sqrt{\frac{\lambda_1}{\lambda_2}}Z_{\lambda_2}
    +\sqrt{1-\frac{\lambda_1}{\lambda_2}}G'
\]
Here $G'\sim\N(0,\Id)$ is independent of $(X_0,G)$.
The variables form a Markov chain $X_0\to Z_{\lambda_2}\to\widetilde Z_{\lambda_1}$, and $\widetilde Z_{\lambda_1}$ and $Z_{\lambda_1}$ have the same conditional law given $X_0$.
The Markov property and the $L^2$ optimality of conditional expectation give $m(\lambda_2)\le m(\lambda_1)$.
If $\lambda_2=0$, then $\lambda_1=0$ and equality holds.

By the vector I--MMSE identity \citep[Theorem~3.14]{polyanskiy2025information}, $\mathcal I$ is absolutely continuous and satisfies
\begin{equation*}
    \mathcal I'(\lambda)=\frac12m(\lambda)
    \quad\text{for almost every }\lambda\ge0
\end{equation*}
Consequently, for $0\le a\le b$,
\begin{equation*}
    \int_a^b m(\lambda)\dd\lambda
    =2\{\mathcal I(b)-\mathcal I(a)\}
\end{equation*}

Both $V$ and $\gamma$ are continuous and of bounded variation on $[\delta,T]$.
Integration by parts for Stieltjes integrals, followed by the change of variables $\lambda=\gamma(u)$, gives
\begin{align}
    \int_\delta^T\gamma(u)\dd V(u)
    ={}&
    \gamma(T)m(\gamma(T))
    -\gamma(\delta)m(\gamma(\delta))
    \notag\\
    &+
    2\{\mathcal I(\gamma(\delta))-\mathcal I(\gamma(T))\}
    \label{eq:integrated-budget-exact}
\end{align}
Since $m$ is nonincreasing and $\mathcal I(0)=0$ by the independence of $X_0$ and $G$ \citep[Theorem~3.2(c)]{polyanskiy2025information},
\begin{equation}
    \gamma(T)m(\gamma(T))
    \le
    \int_0^{\gamma(T)}m(\lambda)\dd\lambda
    =2\mathcal I(\gamma(T))
    \label{eq:low-SNR-endpoint}
\end{equation}
Substituting \eqref{eq:low-SNR-endpoint} into \eqref{eq:integrated-budget-exact} and discarding the nonnegative term $\gamma(\delta)m(\gamma(\delta))$ gives
\begin{equation*}
    \int_\delta^T\gamma(u)\dd V(u)
    \le2\mathcal I(\gamma(\delta))
    =2I(X_0;X_\delta)
\end{equation*}
This proves \eqref{eq:integrated-budget-information}.
The mutual information accumulated over $\lambda\in[0,\gamma(T)]$ in \eqref{eq:low-SNR-endpoint} controls the terminal-time contribution in \eqref{eq:integrated-budget-exact}, giving a bound uniform in $T$.
\end{proof}

\end{document}